\documentclass[sigconf,natbib=false]{acmart}

\setcopyright{none}
\copyrightyear{2026}
\acmYear{2026}
\acmDOI{}
\acmISBN{}
\acmConference[ICAIF '26]{ACM International Conference on AI in Finance}{November 2026}{Milan, Italy}

\RequirePackage[
  datamodel=acmdatamodel,
  style=acmnumeric,
  sortcites=true,
  ]{biblatex}
\usepackage{graphicx}

\begin{document}

%% ── Title ──
\title{Implied Volatility Surface Forecasting Under Earnings-Driven Distribution Shift: Transfer from Ordinary Trading Days}

%% ── Authors ──
\author{Hyunoh Yeo}
\affiliation{%
  \institution{LG AI Research}
  \city{Seoul}
  \country{Republic of Korea}
}

\author{Jaehoon Lee}
\affiliation{%
  \institution{LG AI Research}
  \city{Seoul}
  \country{Republic of Korea}
}

\author{Seunghan Lee}
\affiliation{%
  \institution{LG AI Research}
  \city{Seoul}
  \country{Republic of Korea}
}

\author{Jun Seo}
\affiliation{%
  \institution{LG AI Research}
  \city{Seoul}
  \country{Republic of Korea}
}

\author{Junhyeok Kang}
\affiliation{%
  \institution{LG AI Research}
  \city{Seoul}
  \country{Republic of Korea}
}

\author{Sungdong Yoo}
\affiliation{%
  \institution{LG AI Research}
  \city{Seoul}
  \country{Republic of Korea}
}

\author{Minjae Kim}
\affiliation{%
  \institution{LG AI Research}
  \city{Seoul}
  \country{Republic of Korea}
}

\author{Tae Yoon Lim}
\affiliation{%
  \institution{LG AI Research}
  \city{Seoul}
  \country{Republic of Korea}
}

\author{Sangjun Han}
\affiliation{%
  \institution{LG AI Research}
  \city{Seoul}
  \country{Republic of Korea}
}

\author{Dongwan Kang}
\affiliation{%
  \institution{LG AI Research}
  \city{Seoul}
  \country{Republic of Korea}
}

\author{Hwanil Choi}
\affiliation{%
  \institution{LG AI Research}
  \city{Seoul}
  \country{Republic of Korea}
}

\author{Soonyoung Lee}
\affiliation{%
  \institution{LG AI Research}
  \city{Seoul}
  \country{Republic of Korea}
}

\author{Wonbin Ahn}
\authornote{Corresponding author.}
\affiliation{%
  \institution{LG AI Research}
  \city{Seoul}
  \country{Republic of Korea}
}

\renewcommand{\shortauthors}{Yeo et al.}

%% ── Abstract ──
\begin{abstract} Forecasting models work when test days look like training days. For the implied-volatility surface this usually holds, since the surface changes little from one day to the next. The exception arrives on a schedule. An earnings announcement is known in advance, yet the surface response to it is a discontinuous change in the joint distribution over strikes and maturities. We measure that shift, forecast the shifted surface, and judge the forecast where options trade, against the quoted bid and ask. On $1{,}395$ earnings transitions across 63 names drawn from a 319-underlying option corpus, models that are strong on ordinary days degrade $6.0$ to $7.9\times$ against matched non-event days of the same symbol and month. The model with the lowest ordinary-day error is the worst hit. Event-LoRA, a rank-8 adapter on a surface-sequence Transformer that is pretrained on pre-2022 market transitions and then frozen, comes in $22\%$ under a linear regression fit on past earnings events, significant under two-way clustered tests and in each held-out year. It also beats a transfer-pretrained VAE+LSTM, the strongest deep comparator, with a margin that grows from $7\%$ to $37\%$ as event labels are cut tenfold. Tolerance to scarce labels comes from transfer, while the adapter matches full fine-tuning of the same backbone with $42\times$ fewer trainable weights. Repricing $155{,}206$ held-out contracts at the realized spot, Event-LoRA prices closer to the market than the benchmark in units of the quoted spread, and no model places more prices inside the spread. Under a controlled counterfactual with fills at the quoted bid and ask, it lowers the break-even directional hit rate of a stated policy by $0.42$ percentage points. \end{abstract}

%% ── CCS Concepts ──


%% ── Keywords ──

\maketitle

\section{Introduction}

Equity options allow investors to trade and hedge exposures beyond the directional movement of the underlying asset~\cite{ross1976}. An option's price is the discounted risk-neutral expectation of its payoff, so it depends on the distribution of the terminal price. Because that payoff is nonlinear in the terminal price, the expectation is sensitive to the dispersion and tails of the distribution and not only to its center. The underlying price and the option prices are both forward-looking, but options across a range of strikes resolve the risk-neutral distribution itself, including its uncertainty and tail risk, at a resolution the underlying price alone cannot provide~\cite{breeden1978}. The same dependence makes options hard to value.

The Black--Scholes framework~\cite{black1973} prices a European option from the spot $S$, strike $K$, maturity $T$, rate $r$, and the volatility $\sigma$ of the underlying over $T$. Only $\sigma$ is unobserved, so for a traded option the formula is inverted to recover the $\sigma$ that reproduces the market price. This implied volatility, $\sigma_{\mathrm{IV}}$, measures the uncertainty embedded in the option's price rather than the underlying's realized volatility.

The contracts listed on one underlying differ in strike and maturity, so each implies its own volatility, and together they form the implied-volatility surface $\sigma_{\mathrm{IV}}(K/S,T)$~\cite{cont2002}. Its variation across moneyness prices skew and tail risk, and its variation across maturity reflects when uncertainty is expected to resolve. Desks mark positions, compute Greeks, aggregate risk and post margin against this surface~\cite{occ_stans, optionmetrics}, but single-name quotes are too sparse to form it directly, so they are first fit onto a regular grid~\cite{christoffersen2018}.

\begin{figure}[t]
\centering
\includegraphics[width=\columnwidth]{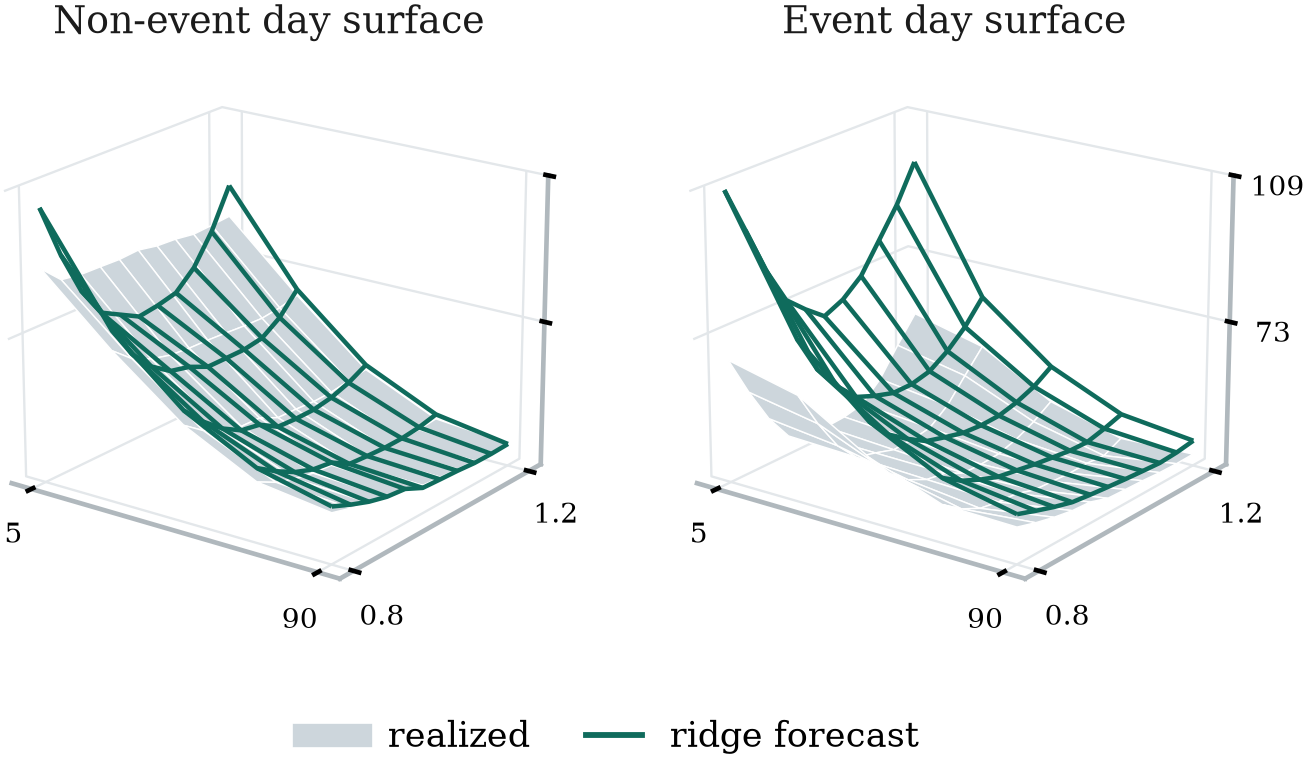}
\caption{AVGO on 2025-06-02 and on its 2025-06-06 reaction day, under one fitted ridge that carries no event indicator. It lands on the realized surface on the ordinary day and fails on the earnings day, $0.463$ masked-MSE against $0.028$, where Event-LoRA reaches $0.006$. Axes are maturity in days, moneyness $K/S$, and IV in percent.}
\Description{Two three-dimensional surface panels side by side. In each panel a solid pale surface is the realized surface and a teal wireframe mesh is the ridge forecast, over axes of maturity in days and moneyness. In the left panel the mesh lies on the solid surface. In the right panel the solid surface has dropped well below the mesh, which stays high over the low-moneyness wing.}
\label{fig:shift}
\end{figure}

On ordinary days the surface is highly persistent and a few factors explain most of its variation~\cite{cont2002, avellaneda2020}. Earnings announcements break that persistence. Once the report is released, event uncertainty resolves and $\sigma_{\mathrm{IV}}$ falls sharply, which is called a volatility crush~\cite{patell1981, dubinsky2019}. The surface the model must predict is then drawn from a different joint distribution over strikes and maturities than the surfaces it conditions on (Figure~\ref{fig:shift}). The timing is known in advance while the magnitude and shape of the fall are not, which makes earnings a natural setting for event-conditioned forecasting. Most related work targets index options and ordinary days, which hides this regime (\S\ref{sec:related}). We benchmark against the strongest non-deep event-conditioned comparator we test, a linear regression from the pre- to the post-event surface fit on past earnings events, which we call the event-linear bar.

A surface forecast matters to the extent that it prices options correctly where they trade. With the other inputs held fixed an option's price is determined by its volatility alone, so a better surface should give better prices, but that link is seldom tested. Most prior work stops at the surface, and work that goes further reports the return of a strategy built on the forecast~\cite{bernales2014, kelly2023}, which measures the whole system rather than the forecast. We instead reprice real contracts with the spot held identical across models and score each price against its quoted bid and ask, the precision the market itself offers. We then ask whether the better surface changes a trading decision when entry and exit happen at quoted prices.

\begin{figure*}[t]
\centering
\includegraphics[width=\textwidth]{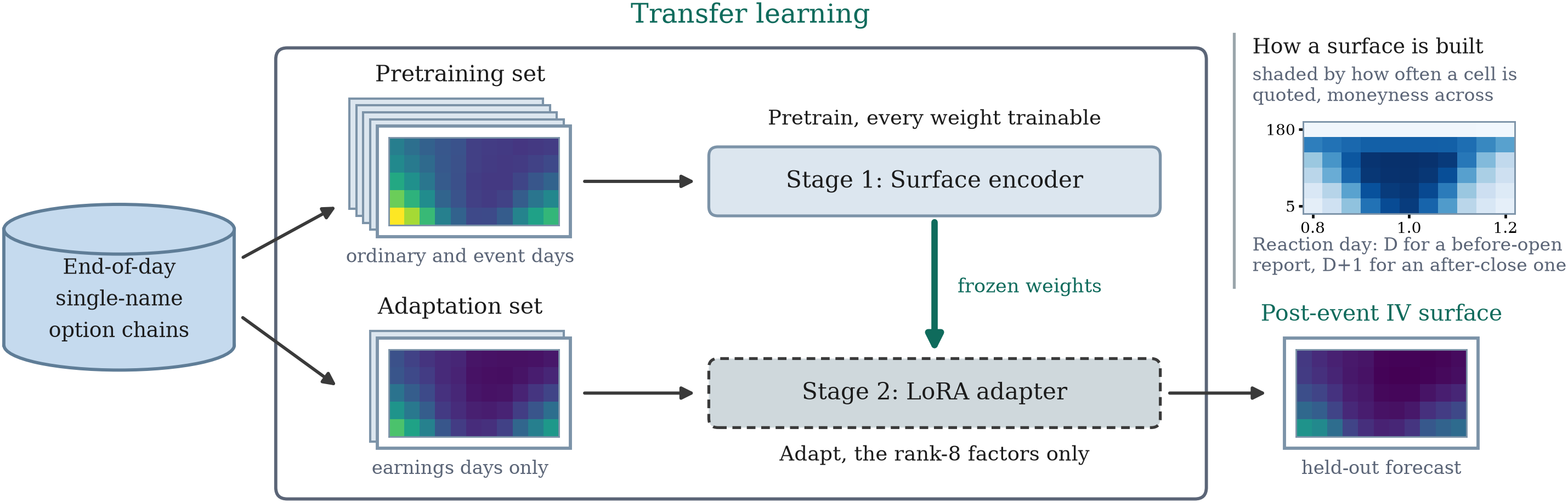}
\caption{The two stages of Event-LoRA. Stage 1 pretrains every weight of the surface encoder on all market transitions through 2021. Stage 2 freezes those weights and trains only the rank-8 adapter matrices, on the 534 earnings transitions. Each card is the mean surface of its set, moneyness across and maturity up, on one shared color scale.}
\Description{A left-to-right schematic. A cylinder labelled end-of-day single-name option chains feeds two stacks of small surface thumbnails, a deep stack for the pretraining set and a shallow one for the adaptation set. Each stack feeds a labelled box, Stage 1 surface encoder and Stage 2 LoRA adapter, and an arrow above each box states which weights are trainable. Both boxes sit inside one frame labelled transfer learning, with a vertical arrow between them marking the weights that stay frozen. A single surface card at the right is the predicted post-event surface.}
\label{fig:pipeline}
\end{figure*}

The building blocks, a Transformer backbone, pretraining, and low-rank adaptation, are standard. Our contributions span task formulation, attribution, and evaluation, and each is tested by its own experiment.
\begin{itemize}
\item A benchmark protocol for single-name post-earnings surface forecasting, built around the event-linear bar. Clearing it requires transfer, and our pipeline comes in $22\%$ under it (\S\ref{sec:surface}).
\item A decomposition of the gain using Event-LoRA (Figure~\ref{fig:pipeline}), in which SurfSeq, a surface-sequence Transformer~\cite{vaswani2017}, is pretrained on market days and adapted to earnings by LoRA~\cite{hu2021lora}. Transfer supplies tolerance to scarce event labels, and the adapter matches full fine-tuning on $42\times$ fewer weights (\S\ref{sec:scarcity}).
\item A spread-denominated evaluation of how far the surface gain propagates, into next-day option prices at the realized spot (\S\ref{sec:price}) and into the break-even directional requirement of a policy that trades at quoted prices (\S\ref{sec:breakeven}).
\end{itemize}

\section{Related Work} \label{sec:related}

\paragraph{Surface forecasting.} Deep IV-surface forecasters include neural networks~\cite{cao2019}, arbitrage-free VAE+LSTM~\cite{zhang2021}, physics-informed convolutional transformers~\cite{pict2022}, multistep ConvLSTM~\cite{medvedev2022}, diffusion models~\cite{diffusion_iv}, and tree-based models~\cite{feds_heterogeneity}. Essentially all were evaluated on index options or average-day dynamics, and even the closest single-name study~\cite{bernales2014} targets average days rather than the earnings transition. We re-implement those that apply, protocol-matched to our event task.

\paragraph{Event risk is priced.} Pricing of earnings-announcement volatility risk is well documented. Patell and Wolfson~\cite{patell1981} show its ex-ante effects on option and stock prices, and later work establishes the negative volatility risk premium~\cite{bakshi2003}, priced non-diversifiable earnings-volatility risk~\cite{barth2014}, the announcement-risk option model of Dubinsky et al.~\cite{dubinsky2019}, and the ex-ante identification of event risk from concave implied-volatility curves~\cite{alexiou2025}. Nearest in spirit is Zhong~\cite{zhong2026}, which identifies macro or index scheduled-event risk from non-spanning maturities and finds that option prices pin down how much variance the event adds but not its skew. We instead target idiosyncratic single-name earnings with ML forecasting rather than structural identification, and we are aware of no work that forecasts the post-event strike--maturity surface from pre-event information and evaluates it on an event-only out-of-sample benchmark.

\paragraph{Pretraining and low-rank adaptation.} Synthetic-prior pretraining followed by market fine-tuning is established for surface reconstruction~\cite{deepsmoothing2020, operatorsmoothing, hyperiv2025}, a different task from transition prediction. Kelly et al.~\cite{kelly2023} extract cross-sectional directional alpha from the surface, and earnings-date direction is also predicted from fundamentals and news sentiment outside the options data~\cite{noseda2026}. Both target the sign of the move, while we forecast the surface itself. Pretrained time-series transfer is now widespread~\cite{chronos}. Low-rank adapters~\cite{hu2021lora} are standard in language and vision and have recently been carried to general time-series forecasting~\cite{zhang2025dlora}, but they are essentially untested on financial surface dynamics, where scarce, sharply non-stationary supervision is exactly the setting adapters are meant for.

\section{Method}

\subsection{Surface representation and data}
Each daily surface is gridded to 11 spot-moneyness points ($K/S\in[0.80,1.20]$) $\times$ 6 maturities (5, 10, 21, 45, 90, 180 days) $=$ 66 cells. The grid is fixed in $(K/S,T)$, not in contracts. A listed option drifts across cells as the spot moves and its maturity shrinks, so each day's surface is rebuilt from that day's chain, with cell $(m,\tau)$ estimated from the contracts quoted that day near $(m,\tau)$. The binary mask $M_t$ records which cells are quoted on day $t$ and is recomputed daily. Every model receives the mask with the surface, and unquoted cells are dropped from every loss and metric rather than imputed. Cells hold log-IV. Implied volatility is positive and moves closer to proportionally than additively, most of all in a crush, where short-dated cells fall by a large fraction of their level and long-dated ones barely move. The logarithm makes those moves comparable across the grid and keeps back-transformed forecasts positive. Log-IV is then z-normalized, $z=(\log\sigma-\mu)/s$, with $\mu$ and $s$ computed on the quoted cells of surfaces through 2021 only, and forecasts are mapped back to IV by inverting both steps. A transition is a 20-day trailing window of surfaces paired with the next-day surface, and an event transition is one whose target is the day the market reacts to an earnings announcement. Loss and metric throughout are masked-MSE,
\[
\frac{\sum_{e,c} M_{ec}\,(\hat{z}_{ec}-z_{ec})^{2}}{\sum_{e,c} M_{ec}},
\]
pooled over target cells $c$ and transitions $e$, where $z_{ec}$ is the realized z-normalized log-IV of the target surface and $\hat{z}_{ec}$ is the model's forecast of it. Every maturity expires after the announcement and so carries event variance, but that variance is a large share of a five-day option's total and a small share of a $180$-day option's. \S\ref{sec:surface} uses that gradient to test whether our gain is mechanical inheritance of the short-dated event variance. Coverage is thin at the long end, with the $180$-day column quoted in only $3.7\%$ of surfaces against $49$--$80\%$ for the five shorter maturities.

\paragraph{Corpus, alignment, and splits.} The data are end-of-day single-name option chains with greeks for 319 US-equity underlyings. The event task uses the subset with earnings records, where 1{,}395 of 1{,}525 announcements map to a valid 20-day transition across 63 underlyings. The reaction day is the first close after the report, D for a before-open report and D$+$1 for an after-close one, taken from the earnings calendar, which is public in advance and introduces no look-ahead. The announcement is not a model input. It decides which model is applied, so on a scheduled reaction day the event-conditioned arms forecast, while the event-blind arms apply one fitted model to every day. Of the 1{,}395 event transitions, 450 in 2024--25 are held out as the out-of-time window (OOT) and 411 in 2022--23 form the validation window, leaving 534 through 2021 for adaptation. Pretraining uses all 78{,}105 transitions through 2021, which include those 534 events. The OOT window enters neither training, tuning, nor the normalization statistics.

\subsection{Model and transfer}
SurfSeq is a surface-sequence Transformer encoder~\cite{vaswani2017} (dim 256, 6 layers, 4 heads, $4{,}172{,}098$ parameters). Each of the 20 input days is encoded as its 66 cells concatenated with its mask, the sequence is self-attended, and a linear head predicts the next 66-cell surface. Training has two stages (Figure~\ref{fig:pipeline}). Stage~1 trains every weight on all 78{,}105 transitions through 2021. Stage~2 freezes those weights and trains a small set of new weights on the 534 earnings transitions alone. The new weights form a low-rank adapter (LoRA)~\cite{hu2021lora}. Each layer's feed-forward sub-layer applies linear maps $h\mapsto W_0h$, with $W_0\in\mathbb{R}^{d_{\text{out}}\times d_{\text{in}}}$ learned in Stage~1. Event-LoRA keeps $W_0$ fixed and adds a learned correction, $h\mapsto(W_0+\tfrac{\alpha}{r}BA)h$, with $A\in\mathbb{R}^{r\times d_{\text{in}}}$, $B\in\mathbb{R}^{d_{\text{out}}\times r}$ and a fixed scale $\alpha$. $A$ and $B$ are the only trainable event parameters, and $\tfrac{\alpha}{r}BA$ is the change that turns the ordinary-day map into the earnings-day map. A single unconstrained correction $C$ of the same shape as $W_0$ would amount to full fine-tuning of those sub-layers. The product $BA$ instead has rank at most $r$ and $r(d_{\text{in}}+d_{\text{out}})$ parameters rather than $d_{\text{in}}d_{\text{out}}$, which with $r{=}8$ in all six layers gives $98{,}304$ trainable weights, $2.4\%$ of the backbone. The rank limit also regularizes, since with 534 events an update confined to eight directions per matrix has less room to fit noise. We fix $r{=}8$ a priori (\S\ref{sec:scarcity}) and tune only the learning rate on event validation. Earnings transitions are under $1\%$ of the pretraining corpus, but the design does not need them balanced. Stage~1 learns general surface dynamics and is never scored on events. Stage~2 sees event transitions only, so neither objective has an imbalance to correct. A backbone pretrained with every earnings transition removed transfers at least as well (\S\ref{sec:surface}). Both stages minimize masked-MSE, Stage~2 early-stops on the 411 validation events, and each of five seeds repeats both stages. SurfSeq denotes the backbone and Event-LoRA the frozen backbone with its adapter, so every SurfSeq row in the tables retrains the backbone and is an ablation.

\subsection{Evaluation protocol}
\paragraph{From a surface to an option price.} To evaluate in price space we reprice each real held-out contract under the forecast surface. Put--call parity ($C-P=D(F-K)$) on the pre-event (entry) chain gives $D$ and $F$, from which we keep the implied rate and the cost of carry $b=\log(F/S)/T$. At the exit maturity we re-derive the discount and set $F_x=S\exp(bT_x)$ under the common spot scenario, using the same entry-chain-implied rate and carry for every arm. Thus, the forecast IV is the only model-specific pricing input. The model's IV at a contract's $(K/S,T)$ is read off the 66-cell forecast by shape-preserving (PCHIP) interpolation in log-moneyness, with linear extrapolation beyond each tenor column's observed range. The interpolated value is blended across the two bracketing tenors and fed to Black--76~\cite{black1976},
\[
V = D\big[\phi F\,\Phi(\phi d_1) - \phi K\,\Phi(\phi d_2)\big],\quad
d_{1,2}=\frac{\log(F/K)\pm\tfrac12\sigma^2T}{\sigma\sqrt T},
\]
$\phi=\pm1$ for calls/puts, with $V$ clamped at zero. The implementation agrees with QuantLib~1.43 to $3.1\times10^{-14}$ relative error on prices above \$1. Prices are formed by repricing at the predicted IV rather than by averaging over an interval, since Black--76 is nonlinear in $\sigma$.

\paragraph{Inference.} We call each forecast under comparison an arm. Surface comparisons use a Diebold--Mariano test~\cite{diebold2002} on the per-window loss differential, with standard errors clustered by week and by symbol. Price comparisons first average contract errors to the event, so a symbol with a large chain cannot dominate, and then bootstrap the paired difference twice, once over symbol clusters and once over week clusters. A comparison is decided only when it survives both sampling and training variation, meaning the interval excludes zero under both clusterings and all five independently trained seeds agree in sign. We also report $P(\text{better})$, the fraction of bootstrap resamples in which our arm is ahead. It is descriptive rather than a significance threshold, and we print it even when it runs against us, so a verdict of ``tie'' does not hide which way the evidence leans.

\section{Experiments}

\subsection{Comparison models} \label{sec:baselines}
Every arm draws on the same surfaces and masks, uses no data after the forecast date, and is scored on the same events. Three arms ignore the announcement and apply one model to every day. \emph{Persistence} carries today's surface forward. \emph{Ridge} regresses tomorrow's surface on today's, and \emph{PCA$+$AR} forecasts the leading principal components with autoregressions. Both are fit on all training transitions, so event days get the same model as any other day. Two arms use the event but train no parameters. \emph{EVQ}~\cite{dubinsky2019} estimates from the pre-event term structure the variance the announcement adds to each moneyness column and removes it as a maturity-independent lump. Being flat in maturity, it cannot express the maturity-dependent crush, so we report it as a structural reference. The \emph{kNN analog} applies the average surface move of the $k$ most similar past earnings transitions. The \emph{event-linear bar} is a linear regression from the pre- to the post-event surface fit only on the 534 adaptation events, with the pre-event surface, its mask and an intercept as inputs, 133 columns for 66 outputs. Cells with fewer than 133 quoted observations fall back to the same regression fit on all training transitions. It is the strongest linear, last-surface event model, so clearing it isolates what nonlinear sequence modeling adds.

The two deep comparators are re-implemented on our grid. \emph{ConvLSTM-256}~\cite{shi2015} runs a convolutional recurrent network over the $11\times6$ surfaces of the window, sized to our grid rather than reproducing Medvedev and Wang~\cite{medvedev2022}. \emph{VAE$+$LSTM}~\cite{zhang2021} forecasts a variational-autoencoder latent code with an LSTM. Each has a \emph{transfer} version, pretrained on transitions through 2021 and then fine-tuned on events, and a \emph{non-transfer} version trained on events only. The SurfSeq ablations are \emph{zero-shot}, with no adaptation, \emph{full fine-tuning} of every backbone weight, and \emph{non-transfer}, trained on events from scratch.

\begin{table}[t]
\centering
\caption{Raw-IV RMSE and mean absolute percentage error (MAPE)~\cite{zhang2021}, mean $\pm$ sample SD over five seeds, with --- where an arm is deterministic and has no seed to vary. Raw-IV units are not comparable to the z-normalized log-IV masked-MSE in the text. Arms run worst to best on held-out RMSE, and bold marks the best in a column.}
\label{tab:rmse}
\setlength{\tabcolsep}{5pt}
\renewcommand{\arraystretch}{1.05}
\resizebox{\columnwidth}{!}{%
\begin{tabular}{lrrrr}
\toprule
 & \multicolumn{2}{c}{Train (534 events)} & \multicolumn{2}{c}{Held-out OOT (450)} \\
\cmidrule(lr){2-3}\cmidrule(lr){4-5}
Model                      &                               RMSE &           MAPE &                               RMSE &           MAPE \\
\midrule
Persistence                &          $0.1690${\tiny$\pm$\,---} &         29.9\% &          $0.2112${\tiny$\pm$\,---} &         39.0\% \\
PCA+AR (event-blind)       &          $0.1331${\tiny$\pm$\,---} &         27.2\% &          $0.1689${\tiny$\pm$\,---} &         36.0\% \\
Ridge (event-blind)        &          $0.0978${\tiny$\pm$\,---} &         19.5\% &          $0.1256${\tiny$\pm$\,---} &         26.9\% \\
EVQ (event-var.\ removal)  &          $0.1096${\tiny$\pm$\,---} &         15.2\% &          $0.1042${\tiny$\pm$\,---} &         16.4\% \\
ConvLSTM-256 (transfer)    &          $0.0359${\tiny$\pm.0009$} &          6.2\% &          $0.0443${\tiny$\pm.0012$} &          8.6\% \\
Event-linear (bar)         &          $0.0410${\tiny$\pm$\,---} &          7.1\% &          $0.0430${\tiny$\pm$\,---} &          8.5\% \\
VAE+LSTM (transfer)        &          $0.0376${\tiny$\pm.0005$} &          6.6\% &          $0.0413${\tiny$\pm.0013$} &          7.7\% \\
SurfSeq (full fine-tuning) &          $0.0326${\tiny$\pm.0026$} &          5.6\% &          $0.0398${\tiny$\pm.0009$} &          7.4\% \\
\textbf{Event-LoRA (ours)} & $\mathbf{0.0320}${\tiny$\pm.0023$} & \textbf{5.4\%} & $\mathbf{0.0394}${\tiny$\pm.0003$} & \textbf{7.3\%} \\
\bottomrule
\end{tabular}}
\end{table}

\begin{table*}[t]
\centering\small
\caption{Held-out masked-MSE at 10/25/50/100\% of the 534 adaptation labels, mean $\pm$ sample SD over three seeds. ``Degrad.'' is the $100\%\to10\%$ increase and Trainable counts event-adapted weights only. The bar cannot be fit at $10\%$. Bold marks the lowest in a column.}
\label{tab:scarcity}
\renewcommand{\arraystretch}{1.0}
\begin{tabular*}{\textwidth}{@{\extracolsep{\fill}}lrrrrrr}
\toprule
Arm                         &                              10\% &                              25\% &                              50\% &                             100\% &           Degrad. &         Trainable \\
\midrule
Zero-shot (no adaptation)   &                            0.2437 &                            0.2437 &                            0.2437 &                            0.2437 &          $+0.0$\% &                 0 \\
PCA+AR (event-blind)        &                            0.6607 &                            0.6607 &                            0.6607 &                            0.6607 &          $+0.0$\% &                 0 \\
Ridge (event-blind)         &                            0.4082 &                            0.4082 &                            0.4082 &                            0.4082 &          $+0.0$\% &                 0 \\
kNN analog (retrieval)      &          $0.1282${\tiny$\pm.020$} &          $0.1093${\tiny$\pm.013$} &          $0.0939${\tiny$\pm.004$} &                          $0.0846$ &         $+51.5$\% &                 0 \\
Event-linear (bar)          &                               --- &          $0.1152${\tiny$\pm.007$} &          $0.0780${\tiny$\pm.001$} &                          $0.0700$ &               --- &           8{,}778 \\
SurfSeq (non-transfer)      &          $0.1726${\tiny$\pm.039$} &          $0.1174${\tiny$\pm.014$} &          $0.0942${\tiny$\pm.012$} &          $0.0761${\tiny$\pm.003$} &        $+126.8$\% &     4{,}172{,}098 \\
ConvLSTM-256 (non-transfer) &          $0.1342${\tiny$\pm.014$} &          $0.1178${\tiny$\pm.013$} &          $0.0825${\tiny$\pm.008$} &          $0.0752${\tiny$\pm.003$} &         $+78.5$\% &     2{,}379{,}009 \\
VAE+LSTM (non-transfer)     &          $0.1411${\tiny$\pm.017$} &          $0.1167${\tiny$\pm.004$} &          $0.0952${\tiny$\pm.006$} &          $0.0809${\tiny$\pm.004$} &         $+74.4$\% &         108{,}658 \\
\addlinespace
ConvLSTM-256 (transfer)     &          $0.0905${\tiny$\pm.008$} &          $0.0834${\tiny$\pm.002$} &          $0.0752${\tiny$\pm.004$} &          $0.0721${\tiny$\pm.003$} &         $+25.5$\% &     2{,}379{,}009 \\
VAE+LSTM (transfer)         &          $0.0816${\tiny$\pm.005$} &          $0.0728${\tiny$\pm.001$} &          $0.0609${\tiny$\pm.001$} &          $0.0588${\tiny$\pm.000$} &         $+38.8$\% &         108{,}658 \\
SurfSeq (full fine-tuning)  &          $0.0608${\tiny$\pm.003$} &          $0.0644${\tiny$\pm.010$} & $\mathbf{0.0549}${\tiny$\pm.002$} &          $0.0560${\tiny$\pm.002$} &          $+8.6$\% &     4{,}172{,}098 \\
\textbf{Event-LoRA (ours)}  & $\mathbf{0.0597}${\tiny$\pm.002$} & $\mathbf{0.0593}${\tiny$\pm.001$} &          $0.0565${\tiny$\pm.003$} & $\mathbf{0.0552}${\tiny$\pm.002$} & $\mathbf{+8.2}$\% & \textbf{98{,}304} \\
\bottomrule
\end{tabular*}
\end{table*}

\subsection{Surface forecasting} \label{sec:surface}

\begin{figure}[t]
\centering
\includegraphics[width=\columnwidth]{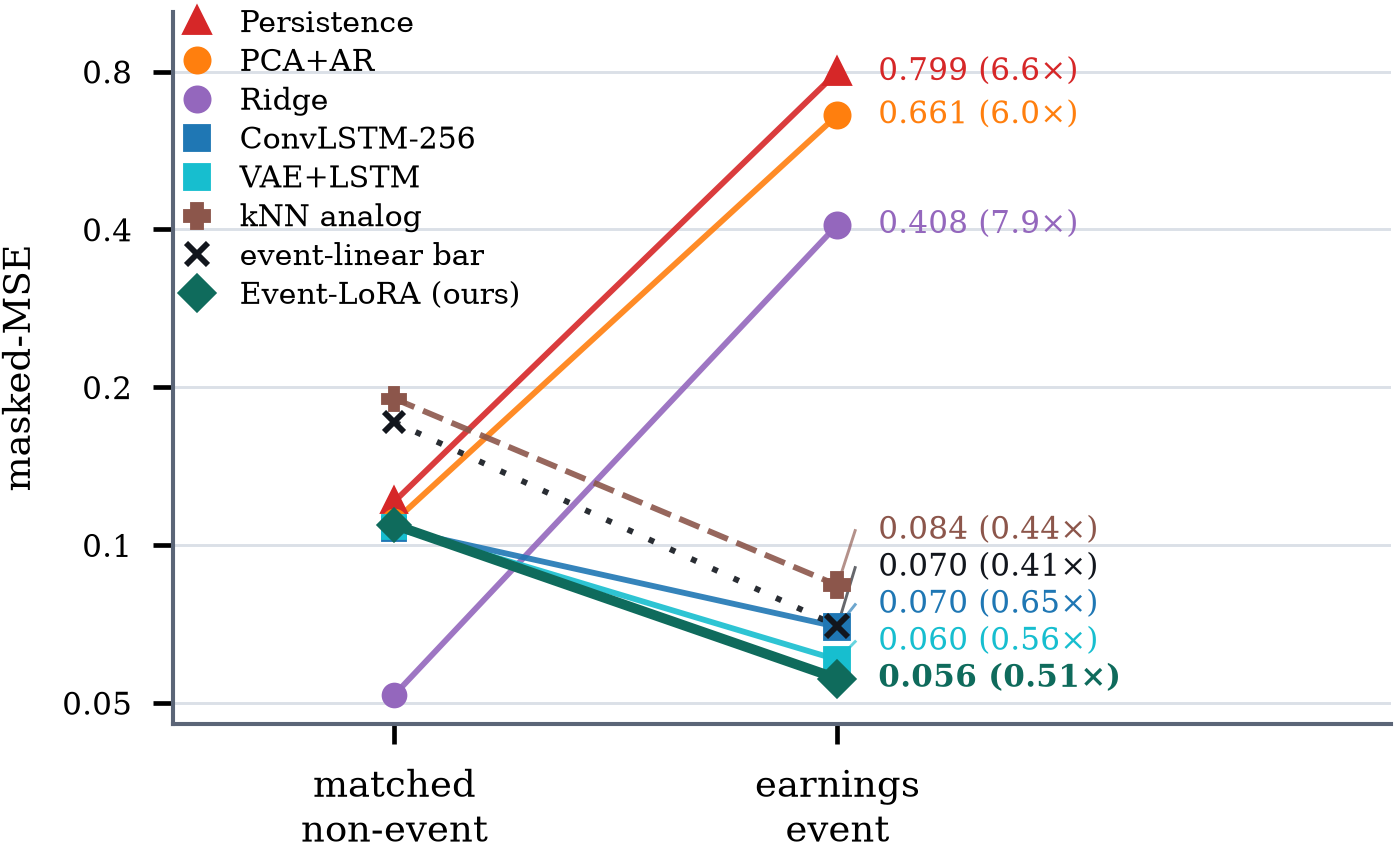}
\caption{Each arm's masked-MSE on the 450 held-out earnings events against a matched non-event transition of the same symbol and year-month, log $y$-axis. Labels give the event-side level and the event-to-non-event ratio.}
\Description{A slope chart on a logarithmic vertical axis. Each arm is drawn as two markers, one at the non-event position on the left and one at the event position on the right, joined by a line segment, with the event-side value and ratio printed beside the right marker. Segments for event-blind arms rise from left to right and segments for event-conditioned arms fall, so the two groups cross between the two positions.}
\label{fig:flip}
\end{figure}

The arms that do not condition on the event collapse on earnings, persistence $0.121\to0.799$, ridge $0.052\to0.408$, and PCA+AR $0.111\to0.661$. The ordering does not merely compress. It inverts (Figure~\ref{fig:flip}).

 Each event is paired with a non-event transition of the same symbol and year-month, so the $6.0$--$7.9\times$ degradation is not an artifact of period or name, and the arm best on non-event days, ridge, degrades most. Every event-conditioned arm moves the other way, $0.41\times$ for the bar, $0.50\times$ for Event-LoRA, $0.56\times$ for VAE+LSTM, and $0.65\times$ for ConvLSTM-256, and because the non-event pool includes pre-announcement run-up days the contrast is conservative. The kNN analog also improves, from $0.190$ to $0.084$, so the regime is learnable by retrieval alone, yet it does not reach the bar at $0.070$. Avoiding the collapse and clearing the bar are separate achievements.

Pretraining alone reaches $0.244$ and event supervision alone, the bar, reaches $0.0700$, and neither reaches what the two do together. Event-LoRA reaches $0.0548\pm0.0007$ masked-MSE over five seeds, $22\%$ under the bar, significant under the paired loss-differential test ($t=3.97$, two-way clustered, every seed on its own) and lower in $67\%$ of the 450 held-out events. The gain holds in each held-out year separately, $24\%$ under the bar in 2024 and $16\%$ in 2025, with all five seeds positive in both. Three controls rule out alternative explanations. The gain is chiefly nonlinearity rather than access to history, since ridge on the same flattened 20-day history reaches $0.071$ against a one-step ridge's $0.077$, while the Transformer gains a further $23\%$ on that history. It is not capacity, since a capacity-matched ConvLSTM reaches $0.074$. And it is not inheritance of the short-dated event-variance lump, since the gain is $34\%$ on short, event-concentrated maturities and $50\%$ on long ones, the reverse of what inheritance predicts.

A benign explanation for the transfer gain is that the backbone stored how these symbols crushed in the past. We close that channel by pretraining a second backbone with every earnings transition removed, $77{,}571$ ordinary windows with no crush, and adapting it identically. It reaches $0.0530\pm0.0006$, $24\%$ under the bar with all five seeds below it, and lower than the all-data backbone adapted the same way, $0.0556$. What transfers is therefore general surface dynamics rather than recalled crushes, while the crush geometry must come from event adaptation, since skipping it scores $0.244$. We do not promote this backbone to the headline pipeline, because it was scored after the held-out window was opened.

Table~\ref{tab:rmse} reports raw-IV RMSE and MAPE~\cite{zhang2021}, scoring each of the five trained models separately. Event-LoRA is lowest in all four columns, $0.0320$ / $5.4\%$ on train and $0.0394$ / $7.3\%$ held out, so a $2.4\%$ adapter does not underfit. Against full fine-tuning, $0.0394$ against $0.0398$, the difference is not decided, since the symbol interval touches zero and three of five seeds agree, and parity is what an adapter has to establish. The decided per-event paired differences all favor Event-LoRA, $+0.0053$ over the bar, $+0.0047$ over ConvLSTM-256 and $+0.0020$ over VAE+LSTM, and they differ from the cell-pooled table, $0.0036$ over the bar, because the bootstrap resamples events. Event-LoRA's train-to-test gap of $23\%$ matches full fine-tuning's $22\%$ and ConvLSTM-256's $23\%$, while the smaller gaps of VAE+LSTM and the bar come from fitting the train set worse, so the adapter does not overfit the 534 events more than the others.

We impose no no-arbitrage constraint in training. The realized surfaces we train and score against are themselves interpolated grids from sparse quotes, and they are not arbitrage-free. A hard constraint would pull the forecast away from its own target. An unconstrained forecast can instead be checked and repaired afterwards, which is how a desk treats a fitted surface. We instead report violation rates on the market-quoted cells of the held-out predictions. Calendar monotonicity rules out calendar-spread arbitrage between adjacent maturities, and butterfly convexity rules out butterfly arbitrage across adjacent strikes. Event-LoRA violates calendar monotonicity on $1.85\%$ of adjacent-tenor pairs and butterfly convexity on $3.75\%$ of moneyness triples, against $0.89\%$ and $3.85\%$ for the bar. The realized surface violates at $3.23\%$ and $5.41\%$, so our forecasts violate less than the truth does on both axes. Calendar violations can be removed by isotonic regression, replacing each moneyness column with the closest calendar-consistent sequence in least squares via pool-adjacent-violators, which cuts them to $0.015\%$ at $+0.0001$ masked-MSE. Butterfly violations are not addressed by it.

\subsection{Label scarcity and the cost of adaptation} \label{sec:scarcity}

Event labels accrue only as fast as the corporate calendar allows, about four per company a year. We compare twelve arms at $10$, $25$, $50$ and $100\%$ of the 534 adaptation events, three seeds each (Table~\ref{tab:scarcity}), with nested subsets drawn as whole events and every arm early-stopping on the same 411-event validation window. Only the number of gradient-bearing adaptation events varies, so the experiment measures sensitivity to adaptation labels at a fixed validation set rather than total labeled-data efficiency. Zero-shot, ridge and PCA$+$AR use no event labels and are flat by construction.

The event shock is low-dimensional, with participation-ratio effective rank $5.4$ of $66$ on the $\le$2023 events and $69\%$ of variance in the top five modes, which is why we fixed $r{=}8$ before opening the held-out window. The low rank belongs to the shock, not to the update that produces it. Probing a matched full-fine-tuned checkpoint, the weight update is only moderately low-rank, with per-matrix effective rank 31 to 73 of 256, and it is not concentrated in the feed-forward sub-layers where we place the adapter. Resetting attention to its pretrained values costs $34\%$ on event validation against $18\%$ for the feed-forward. Event-LoRA's efficiency is therefore an empirical result, and the scarcity curve below measures it directly.

Table~\ref{tab:scarcity} separates two effects. Tolerance to label scarcity comes chiefly from transfer. Under a tenfold cut the non-transfer deep arms degrade $74$ to $127\%$, against $25.5\%$ and $38.8\%$ for the same ConvLSTM and VAE+LSTM pretrained first. The kNN analog degrades only $51.5\%$ and at a tenth of the labels beats every non-transfer deep arm, so non-parametric memory gives scarcity tolerance without transfer, though not accuracy, since it plateaus at $0.0846$ against the bar's $0.0700$. The adapter instead lowers the cost of adaptation, tracking full fine-tuning at every ratio. Re-run at five seeds at full supervision, full fine-tuning reaches $0.0577\pm0.0047$ against Event-LoRA's $0.0553\pm0.0015$, a paired difference of $-0.0024$ ($t=1.25$, df $=4$). Against a $0.005$ masked-MSE margin, which we set here, non-inferiority holds ($t=-3.81$, $p=0.010$, $95\%$ CI $-0.0079$ to $+0.0030$), with the point estimate favoring the adapter. These values differ slightly from \S\ref{sec:surface} because this curve holds one backbone fixed and varies only adaptation. With $10\%$ of the labels Event-LoRA, at $0.0597$, beats every non-transfer arm trained on all of them and the transfer ConvLSTM, and only the transfer VAE+LSTM at full supervision, $0.0588$, stays ahead.

VAE+LSTM is the closest competitor and a tie on trainable size, $108{,}658$ weights against our $98{,}304$, with far lower inference cost as a complete model. What separates them is label robustness. Event-LoRA is lower at every ratio and the margin widens monotonically as labels fall from $100$ to $10\%$, by $6.6$, $7.9$, $22.8$ and $36.7\%$, with degradation $+8.2\%$ against $+38.8\%$. On the $745$-event pool below the pair is $+26.2\%$ against $+46.7\%$, so the size of the gap depends on the pool while the ordering holds.

On a pool extended to $\le$2022, 745 events, transfer remains dominant, with the tenfold cut costing non-transfer arms $43$ to $83\%$ against $25$ to $47\%$ for transfer arms. Label efficiency is therefore a property of transfer, and the adapter delivers the accuracy of full fine-tuning at $2.4\%$ of the trainable weights.

\subsection{From surface accuracy to option-price accuracy} \label{sec:price}

This experiment and the next control the underlying price, so that a price difference is attributable to the surface rather than to a directional view. Here every arm is scored at the realized next-day spot, and in \S\ref{sec:breakeven} every arm receives the same realized jump magnitude. The question is whether, given where the underlying went, the forecast surface supplies the volatility level and shape that the move leaves undetermined.

We reprice 155{,}206 real held-out contracts across 433 events and 62 symbols and score them on the realized next-day quote. Seventeen events have no contract with a valid two-sided quote on both chains after the liquidity filter and drop out. We normalize each error by the contract's quoted bid--ask spread, the precision the market itself offers, so an error inside the spread is one the market does not resolve.

\begin{table}[t]
\centering\small
\caption{Next-day option-price accuracy at the realized spot on $155{,}206$ held-out contracts (433 events, 62 symbols), five seeds. Every arm is supplied the underlying's actual next-day price, so only the surface differs. Errors are normalized by the quoted bid--ask spread and by the contract premium, and inside is the fraction of prices landing inside the spread. Bold marks the best model value in each column, and the text reports which differences are decided.}
\label{tab:price}
\setlength{\tabcolsep}{5pt}
\renewcommand{\arraystretch}{1.05}
\begin{tabular}{lrrr}
\toprule
Arm                            &  $|$err$|$/spr. & $|$err$|$/prem. &          inside \\
\midrule
Persistence                    &        $2.6240$ &        $0.3844$ &        $0.3800$ \\
ConvLSTM-256 (transfer)        &        $0.6791$ &        $0.1139$ &        $0.5853$ \\
Event-linear (bar)             &        $0.6393$ &        $0.1117$ &        $0.5944$ \\
VAE+LSTM (transfer)            &        $0.6145$ &        $0.1060$ &        $0.6050$ \\
SurfSeq (full fine-tuning)     &        $0.6039$ & $\mathbf{0.1032}$ &      $0.6062$ \\
\textbf{Event-LoRA (ours)}     & $\mathbf{0.6035}$ & $\mathbf{0.1032}$ & $\mathbf{0.6071}$ \\
\addlinespace
\emph{realized-surface (ref.)} & \emph{0.4305}   & \emph{0.0801}   & \emph{0.6988}   \\
\bottomrule
\end{tabular}
\end{table}

Event-LoRA reaches $0.6035$ spreads, the lowest of any model arm (Table~\ref{tab:price}). Its margin over the bar is $+0.0358$ and over ConvLSTM-256 $+0.0756$, both decided under symbol and week clusterings and five of five seeds. Normalizing the same errors by contract premium instead of by spread ranks the arms the same way and decides one comparison further, since VAE+LSTM is then behind us as well, by $+0.0028$ with both intervals clear of zero and five of five seeds. It also places more prices inside the quoted spread than the bar and than ConvLSTM-256, $60.7\%$ of the $155{,}206$ contracts against $59.4$ and $58.5\%$, and no model arm places more. It matches full fine-tuning of the same backbone at $+0.0004$, a difference our test cannot resolve, while training $2.4\%$ of the parameters. Against the bar, mean pricing error falls from $11.2\%$ to $10.3\%$ of premium, an $8\%$ relative reduction, and from $0.64$ to $0.60$ spreads, averaged over $155{,}206$ contracts marked on reaction days. The per-contract margin over the transfer VAE$+$LSTM is smaller, $0.28\%$ of premium. That margin is measured with the full adaptation pool. With a tenth of the event labels the surface-error gap widens to $37\%$ (\S\ref{sec:scarcity}), and a short event history is the normal case for a newly covered name.

Two rows bound what the surface can buy. The realized-surface row at $0.4305$ is what a perfect 66-cell surface reaches through the same pricing pipeline, so the residual there is grid interpolation rather than forecast error. At a shared forecast spot every arm instead lands within hundredths of a spread of every other, including that row, so the realized-spot comparison is the one that separates surfaces at all.

\subsection{The break-even directional requirement} \label{sec:breakeven}

This subsection carries the question to a decision, as a controlled counterfactual rather than a backtest. With the underlying channel fixed, how much directional burden does a better surface remove from whatever spot forecaster is attached to it?

A price forecast is decision-relevant only through a policy, so we state one. An arm enters a contract when its predicted next-day mid clears the current quote by $\tau$ times the entry half-spread plus the round-trip fee of \$0.005 per leg. Positions exit at the realized bid when long and the realized ask when short, so the reported P\&L is a traded fill rather than a mid-to-mid valuation. Expected P\&L is exactly linear in the directional hit rate $p$ on the underlying. Each arm therefore has a closed-form break-even directional hit rate
\[
p^\star=\frac{-\mu_{\text{wrong}}}{\mu_{\text{right}}-\mu_{\text{wrong}}},
\qquad \mu_{\text{right}}>0>\mu_{\text{wrong}},
\]
where $\mu_{\text{right}}$ and $\mu_{\text{wrong}}$ are the arm's mean per-event P\&L when the directional call is right and wrong respectively. The counterfactual supplies the realized earnings-jump magnitude identically to every arm, so only directional correctness varies, and passes each spot scenario through Black--76, so an option's response is set by its own delta, gamma, vega, strike and tenor rather than moving with the underlying one-for-one.

Under the stated common point-price policy at $\tau{=}1$, Event-LoRA lowers the break-even directional hit rate from $55.398\%$ for event-linear to $54.980\%$, a reduction of $0.418$ percentage points. The cluster interval runs $0.228$ to $0.631$pp by symbol and $0.243$ to $0.612$pp by week, five of five seeds agree in sign, and the reduction holds in each OOT year separately. The result is specific to the stated $\tau{=}1$ policy. Under rate-matched entry the ordering reverses, because $p^\star$ is a ratio whose denominator moves with how selective a policy makes each arm.

Table~\ref{tab:breakeven} lists every arm with its trainable parameter count. Event-LoRA has the lowest $p^\star$ of any model arm. It sits within $0.001$ percentage points of the realized-surface reference, $54.980\%$ against $54.979\%$. Against ConvLSTM-256 and VAE+LSTM, each comparison satisfies one of our two requirements and fails the other, so we report both undecided. Neither is the balanced null a tie would suggest. $P(\text{better})$ is $0.96$ to $0.99$ against ConvLSTM-256 and $0.98$ against VAE+LSTM. Event-LoRA leans that way on $24\times$ fewer event parameters than ConvLSTM-256 and $42\times$ fewer than full fine-tuning.

\begin{table}[t]
\centering\small
\caption{Break-even directional hit rate $p^\star$ at $\tau{=}1$, lower is better, five seeds, with the realized jump magnitude supplied identically to every arm. Marks and $P$ are against Event-LoRA. $\checkmark$ means the cluster interval excludes zero under both clusterings, or that all five seeds agree in sign.}
\label{tab:breakeven}
\setlength{\tabcolsep}{3pt}
\renewcommand{\arraystretch}{1.05}
\resizebox{\columnwidth}{!}{%
\begin{tabular}{lrrccl}
\toprule
 & & & \multicolumn{2}{c}{robust across} & \\
\cmidrule(lr){4-5}
Arm & Trainable & $p^\star$ & symbols \& weeks & retraining & $P(\text{better})$ \\
\midrule
Persistence                    &                 0 &          63.038\% & $\checkmark$     & $\checkmark$ & 1.000 / 1.000 \\
Event-linear (bar)             &           8{,}778 &          55.398\% & $\checkmark$     & $\checkmark$ & 1.000 / 1.000 \\
ConvLSTM-256 (transfer)        &     2{,}379{,}009 &          55.131\% & $\times$         & $\checkmark$ & 0.959 / 0.995 \\
VAE+LSTM (transfer)            &         108{,}658 &          55.105\% & $\checkmark$     & $\times$     & 0.975 / 0.983 \\
SurfSeq (full fine-tuning)     &     4{,}172{,}098 &          55.025\% & $\times$         & $\times$     & 0.917 / 0.894 \\
\textbf{Event-LoRA (ours)}     & \textbf{98{,}304} & \textbf{54.980\%} & ---              & ---          & ---           \\
\emph{realized-surface (ref.)} &        \emph{---} &   \emph{54.979\%} & $\times$         & $\times$     & 0.487 / 0.483 \\
\bottomrule
\end{tabular}}
\end{table}

Our $0.418$pp over the bar is a quality difference rather than a selectivity one. Both enter at nearly the same rate, $75.2\%$ of contracts against the bar's $75.1\%$, while the bar is worse on both legs, $0.3800$ against $0.3828$ when the direction is right and $-0.4720$ against $-0.4674$ when it is wrong.

\section{Limitations} \label{sec:limitations}

(i) The primary split is temporal. A 5-fold leave-symbols-out control still comes in $25\%$ under the refit bar, and the earnings-free pretraining control of \S\ref{sec:surface} $24\%$ under it, which together close the memorized-crush channel. (ii) The event panel is 63 underlyings, and events accumulate at about four per company a year. We test one asset class, one horizon, one event type, and one model per architecture family, so the ranking is our best model rather than an architectural law. Other scheduled corporate events, such as capital markets days, share the known-date, unknown-outcome structure and would test whether the adapter transfers across event types. (iii) Three seeds on a shared backbone separate transfer from non-transfer but not the adapter from full fine-tuning at reduced ratios. (iv) Both price experiments supply the realized spot or jump magnitude to every arm, so their levels are not deployable requirements, and an ex-ante level depends on the spot forecaster attached. (v) Hedging, dollar P\&L, margin and capital need intraday data beyond our end-of-day scope. (vi) The surface informs volatility magnitude and option value, not direction, consistent with identification results where the recoverable component of scheduled-event risk is variance rather than skew~\cite{zhong2026}, so the break-even result is a reduced directional requirement, not directional skill.

\section{Conclusion}

Average-day IV-surface benchmarks hide the regime that matters. On earnings, ordinary-day forecasters collapse against matched controls, and clearing the strongest non-deep event bar requires transfer. Pretraining works even with every earnings transition removed while skipping event adaptation fails, so general surface dynamics transfer and the crush geometry is learned from events. Tolerance to scarce labels comes from transfer, and a rank-8 adapter matches full fine-tuning on $2.4\%$ of the weights. Measured against quoted spreads with the spot held fixed, the surface gain carries into next-day option prices and lowers the directional hit rate that a policy trading at quoted prices needs to break even.

%% ── References ──
\printbibliography

\end{document}